%% file: main.tex
\RequirePackage{fix-cm}
\documentclass[letterpaper,twocolumn]{article}
\usepackage[T1]{fontenc}
\usepackage{newtxtext,helvet,courier}
\usepackage[width=7in,height=9in,top=0.75in,columnsep=0.375in]{geometry}
\usepackage{microtype,placeins}
\usepackage{graphicx,booktabs,caption}
\usepackage{algorithm,algorithmic}
\usepackage{amsmath,amssymb,amsthm,array}
\usepackage{natbib}
\setcitestyle{aysep={}}
\usepackage{titlesec}
\titleformat{\section}{\centering\large\bfseries}{\thesection}{0.6em}{}
\titleformat{\subsection}{\raggedright\bfseries\fontsize{11}{12}\selectfont}{\thesubsection}{0.6em}{}
\titlespacing*{\section}{0pt}{2ex plus .5ex minus .2ex}{3pt plus 2pt minus 1pt}
\titlespacing*{\subsection}{0pt}{2ex plus .5ex minus .2ex}{3pt plus 2pt minus 1pt}
\titleformat{\paragraph}[runin]{\bfseries}{}{0pt}{}
\titlespacing*{\paragraph}{0pt}{1.35ex plus .4ex minus .15ex}{.5em}
\usepackage{xcolor}
\definecolor{CiteBlue}{HTML}{1855A0}
\definecolor{RefTeal}{HTML}{006D65}
\definecolor{URLPurple}{HTML}{713D91}
\usepackage[hyphens]{url}
\usepackage[hyperfootnotes=false]{hyperref}
\usepackage{bookmark}
\newcommand{\PaperTitle}{Multi-Objective Dueling Bandits for Fixed-Confidence Pareto Set Identification}
\hypersetup{
    pdftitle={\PaperTitle},
    pdfauthor={Ji Cheng, Song Lai, Tingli Xie, Xufeng Huang},
    pdflang={en},
    pdfdisplaydoctitle=true,
    colorlinks=true,
    citecolor=CiteBlue,
    linkcolor=RefTeal,
    urlcolor=URLPurple,
    bookmarksnumbered=true,
    bookmarksopen=true,
    bookmarksopenlevel=1
}

\newtheorem{definition}{Definition}
\newtheorem{theorem}{Theorem}
\newtheorem{corollary}{Corollary}
\newtheorem{proposition}{Proposition}
\newtheorem{lemma}{Lemma}
\newtheorem{remark}{Remark}

\newcommand{\arms}{\mathcal{K}}
\newcommand{\objs}{\mathcal{D}}
\newcommand{\pareto}{\mathcal{P}^{\star}}
\newcommand{\safelabel}{\textup{safe}}
\newcommand{\epspareto}{\mathcal{P}_{\epsilon}^{\star,\safelabel}}
\newcommand{\activeset}{\mathcal{A}}
\newcommand{\cert}{\mathcal{C}}
\newcommand{\dom}{\succ}
\newcommand{\safedom}{\succ_{\epsilon}^{\safelabel}}
\newcommand{\half}{\frac{1}{2}}
\newcommand{\thetazero}{\theta_{0}}
\newcommand{\thetaone}{\theta_{1}}
\newcommand{\rad}{\operatorname{rad}}
\newcommand{\kl}{\operatorname{kl}}
\newcommand{\E}{\mathbb{E}}
\newcommand{\algname}{\textup{\textsc{ParetoDuel-Elim}}}

\title{\bfseries Multi-Objective Dueling Bandits for\\Fixed-Confidence Pareto Set Identification}
\author{
    \textbf{Ji Cheng}\textsuperscript{1,2},
    \textbf{Song Lai}\textsuperscript{2},
    \textbf{Tingli Xie}\textsuperscript{1},
    \textbf{Xufeng Huang}\textsuperscript{1}\thanks{Corresponding author.}\\[3pt]
    \normalsize\textsuperscript{1}School of Aerospace Engineering, Huazhong University of Science and Technology\\
    \normalsize\textsuperscript{2}Department of Computer Science, City University of Hong Kong\\
    \normalsize\href{mailto:J.Cheng@my.cityu.edu.hk}{J.Cheng@my.cityu.edu.hk},
    \href{mailto:songlai2-c@my.cityu.edu.hk}{songlai2-c@my.cityu.edu.hk},
    \href{mailto:xietl@hust.edu.cn}{xietl@hust.edu.cn},
    \href{mailto:huangxufeng@hust.edu.cn}{huangxufeng@hust.edu.cn}
}
\date{}

\begin{document}
\maketitle
\begingroup
\renewcommand{\thefootnote}{}
\footnotetext{Extended version of the paper accepted at AAAI-27. The conference version is \copyright~2027 Association for the Advancement of Artificial Intelligence, licensed under \href{https://creativecommons.org/licenses/by/4.0/}{CC BY 4.0}.}
\endgroup
\pdfbookmark[1]{Abstract}{abstract}
{\small\input{Sections/00_abstract}}

\input{Sections/01_introduction}
\input{Sections/02_related_work}
\input{Sections/03_problem}
\input{Sections/04_method}
\input{Sections/05_theory}
\input{Sections/06_experiments}
\input{Sections/07_conclusion}

\FloatBarrier
\clearpage

\input{main.bbl}
\clearpage
\raggedbottom
\appendix
\setcounter{secnumdepth}{2}
\input{Sections/08_upper_bound}
\input{Sections/09_lower_bounds}
\input{Sections/10_protocols}
\input{Sections/11_scope}
\end{document}

%% file: Sections/00_abstract.tex
\begin{abstract}
Sequential decision problems often involve conflicting criteria whose cardinal rewards are costly or unavailable, whereas human or learned evaluators can reliably compare two alternatives on a single criterion.
We study fixed-confidence Pareto set identification under multi-objective dueling bandit (MODB) feedback, where each query compares two arms on one objective and observes a noisy Bernoulli preference rather than a vector reward.
This setting reduces neither to scalar dueling bandits, which collapse trade-offs to one winner or ranking, nor to reward-based Pareto identification, which requires arm-level mean vectors.
Pareto dominance creates an asymmetry in sampling. Certifying dominance requires evidence on every objective, whereas a single blocking objective suffices to refute it.
Building on this insight, we propose \algname{}, a certificate-based elimination algorithm with adaptive threshold-crossing allocation over an all-arm challenger pool.
Without assuming latent utilities, transitivity, or scalarization, \algname{} is $(\epsilon,\delta)$-PAC under independent comparisons and threshold separation.
Its charged-fact complexity decomposes into a favorable certificate term $\widetilde O((D(K-W)+W(K-1))/\Gamma^2)$ for $K$ arms, $D$ objectives, front size $W$, and threshold gap $\Gamma$, plus an explicit initialization and discovery overhead.
A matching change-of-measure lower bound on a front-size-$W$ hard family for all $D\ge 2$ shows that the certificate term is unavoidable up to logarithmic factors.
On five benchmarks spanning multi-objective optimization, real indicator tables, and an LLM-judge pilot, AllObjective-Elim uses $1.57$ to $7.69$ times as many comparisons as \algname{} under matched unscaled confidence radii. Both methods return valid Pareto brackets in every run.
The code is available at \url{https://github.com/jicheng9617/MODB}.
\end{abstract}

%% file: Sections/01_introduction.tex
\section{Introduction}

Sequential decision systems routinely evaluate alternatives under conflicting criteria.
Recommendation policies balance relevance, novelty, safety, and latency, interactive design trades off performance, cost, and feasibility, and model alignment evaluates responses along helpfulness, factuality, harmlessness, and conciseness.
In these domains, eliciting calibrated scalar scores or full cardinal reward vectors is often far less reliable than asking which of two alternatives is better on a single criterion.
This motivates a pure-exploration bandit framework that preserves ordinal per-criterion feedback while recovering the full set of efficient trade-offs.

Existing bandit paradigms leave a structural gap between ordinal feedback and multi-objective set recovery.
Classical dueling bandits learn from pairwise comparisons \citep{yue2012karmed,bengs2021survey}, yet collapse preference matrices into a single winner or ranking rule such as a Condorcet, Copeland, Borda, or tournament solution \citep{zoghi2014rucb,zoghi2015copeland,ramamohan2016tournament,dudik2015contextual}.
Such scalar targets erase genuine incomparability across objectives.
Conversely, multi-objective multi-armed bandits (MOMABs) target Pareto fronts and Pareto regret \citep{drugan2013momab,auer2016pareto,crepon2024pareto,cao2026preference}, yet assume that pulling an arm reveals a noisy cardinal reward vector.
When preferences are non-transitive or lack latent utilities, arm-level mean vectors need not exist, leaving reward-based Pareto identification undefined.
Dueling on partially ordered sets \citep{audiffren2017posets} relaxes single-winner targets to maximal elements of a hidden poset, yet compresses all criteria into one latent comparability oracle and discards which objective blocks dominance.

We formulate fixed-confidence Pareto set identification from multi-objective dueling bandit (MODB) feedback.
Given $K$ arms and $D$ objectives, each objective $d$ has an unknown reciprocal preference matrix $P^d=(p_{ij}^{d})$, where $p_{ij}^{d}$ is the probability that arm $i$ beats arm $j$ on objective $d$.
Arm $i$ Pareto-dominates arm $j$ when $p_{ij}^{d}\ge 1/2$ on every objective and strictly exceeds $1/2$ on at least one objective, inducing a directed dominance graph whose zero-in-degree vertices form the Pareto set $\pareto$.
Because preferences near a dominance threshold are statistically non-identifiable, fixed-confidence learning targets an $(\epsilon,\delta)$-PAC bracket $\pareto\subseteq\widehat{\mathcal P}\subseteq\epspareto$ that retains every true Pareto arm while removing every arm safely dominated with margin $\epsilon$.

Our central insight is a sampling asymmetry inherent in Pareto dominance as a conjunction across objectives.
Certifying that challenger $i$ safely dominates candidate $j$ requires statistical evidence on all $D$ objectives, whereas refuting that candidate dominance relation often requires only a single blocking objective on which $i$ loses to $j$.
We instantiate this principle in \algname{}, which combines anytime safe dominance and short-circuit rejection certificates with threshold-crossing objective allocation.
Because non-transitive preference graphs can contain cycles where an eliminated arm is the sole witness against another arm, \algname{} removes certified losers only from the active output set while retaining all arms as challengers.

Our contributions are fourfold:
\begin{itemize}
    \item \textbf{Model-free MODB formulation.} We formalize fixed-confidence Pareto set identification from objective-wise Bernoulli duels with bracket target $\pareto\subseteq\widehat{\mathcal P}\subseteq\epspareto$, without latent utilities, transitivity, or scalarization.
    \item \textbf{Certificate-driven algorithm.} \algname{} pairs safe dominance and short-circuit rejection certificates with a mutually exclusive threshold-crossing objective priority over an all-arm challenger pool.
    \item \textbf{Soundness and complexity decomposition.} We prove $(\epsilon,\delta)$-PAC correctness (Theorem~\ref{thm:pac}, Corollary~\ref{cor:finite-pac}), derive a general charged-fact bound (Theorem~\ref{thm:upper}), and decompose it into the favorable certificate complexity $\widetilde O((D(K-W)+W(K-1))/\Gamma^2)$ (Corollary~\ref{cor:width}) plus explicit initialization and discovery overhead (Corollaries~\ref{cor:search-cost}--\ref{cor:favorable-scheduler}).
    \item \textbf{Matching lower bound and matched-radius evaluation.} We prove an instance-dependent lower bound (Theorem~\ref{thm:lower}) and a front-size-$W$ hard family for all $D\ge 2$ matching the certificate count up to logarithmic factors. Under matched unscaled radii ($c=1.0$), \algname{} reduces the comparison count by a factor of $1.57$ to $7.69$ relative to AllObjective-Elim on the five tasks in Table~\ref{tab:matched-main-results}. We also examine front-size scaling and near ties.
\end{itemize}

%% file: Sections/02_related_work.tex
\section{Related Work}

\textbf{Dueling bandits.}
Dueling bandits study online learning from pairwise comparisons rather than cardinal rewards \citep{yue2009ir,yue2011beat,yue2012karmed}.
Prior work develops regret and pure-exploration algorithms for Condorcet, Copeland, Borda, von Neumann, and general tournament solutions \citep{zoghi2014rucb,zoghi2015copeland,dudik2015contextual,ramamohan2016tournament,falahatgar2018limits}, Condorcet winner testification \citep{haddenhorst2021testification}, Bayesian and reduction methods \citep{ailon2014reducing,wu2016double}, and ordinal rank elicitation \citep{busaFekete2014pac,xu2019qualitative}.
These methods seek a single winner or ranking over one preference matrix, whereas MODB targets a set-valued Pareto front induced jointly by $D$ objective-wise matrices.

\textbf{Multi-objective bandits and Pareto identification.}
MOMAB research spans Pareto regret, scalarization, generalized Gini welfare, contextual structure, hardness gaps, offline learning, and lexicographic orders \citep{drugan2013momab,busaFekete2017ggi,huyuk2021lexicographic,cheng2024hierarchize,xue2024lipschitz,davoodi2026stochastic,guan2026harder,cheng2026offline,xue2026beyond}, noting that front coverage is stronger than Pareto regret \citep{xuKlabjan2023pareto,cao2026preference}.
Building on fixed-confidence pure exploration \citep{garivier2016optimal,degenne2019pure}, \citet{auer2016pareto} and \citet{crepon2024pareto} established bounds and Track-and-Stop algorithms for vector-reward Pareto front identification, followed by relaxed, fixed-budget, linear, constrained, group, posterior-sampling, and bootstrapped-reuse variants \citep{kone2023relaxed,kone2024fixedbudget,kone2025linear,kone2025constrained,kone2025posterior,kim2025bootstrapped,shahverdikondori2025bestgroup}.
All of these methods observe cardinal reward vectors and rely on arm-level means $\mu_i\in\mathbb{R}^D$, which need not exist under model-free pairwise preferences $p_{ij}^d$.

\textbf{Preference-aware and cone-ordered optimization.}
Preference-centric MOMAB and preference-based multi-objective optimization elicit user feedback to locate one preferred solution \citep{shao2023eliciting,ozaki2024active,huang2024direct,cao2026preference}, while augmented-feedback dueling and RLHF judge pipelines typically fit a single reward or preference model \citep{ouyang2022training,zheng2023judging,wang2024helpsteer2,wang2026augmented}.
Vector-optimization and preference-cone pure-exploration works learn Pareto sets under incomplete preferences ordered by a known cone \citep{ararat2023vector,karagozlu2024pareto,shukla2024prepex,das2025frappe}.
Unlike those formulations, MODB observes neither cardinal vectors nor a known ordering cone and recovers the full model-free Pareto bracket.

\textbf{Dueling on partially ordered sets.}
\citet{audiffren2017posets} study hidden-poset dueling to identify maximal elements via UnchainedBandits.
Collapsing objective-wise comparisons into a latent comparability oracle discards which coordinate blocks dominance, forfeiting the short-circuit rejection that drives MODB efficiency (Table~\ref{tab:related-comparison}).

\begin{table*}[t]
\centering
\small
\setlength{\tabcolsep}{3pt}
\begin{tabular}{@{}>{\raggedright\arraybackslash}p{0.13\textwidth}>{\raggedright\arraybackslash}p{0.16\textwidth}>{\raggedright\arraybackslash}p{0.13\textwidth}>{\raggedright\arraybackslash}p{0.13\textwidth}>{\raggedright\arraybackslash}p{0.15\textwidth}>{\raggedright\arraybackslash}p{0.23\textwidth}@{}}
\toprule
Work & Observation model & Unknown object & Target & Main assumption & Distinction from MODB \\
\midrule
\citet{auer2016pareto} & Pull arm, noisy reward vector & Arm mean $\mu_i$ & Pareto set of means & Cardinal vector rewards & MODB observes $p_{ij}^{d}$, not $\mu_i^d$, and non-transitive pairs need not admit arm means. \\
\citet{crepon2024pareto} & Vector samples, Track-and-Stop & Arm mean $\mu_i$ & Optimal Pareto front & Cardinal KL alternatives & Independent $(i,j,d)$ modeling loses conjunctive short-circuit rejection. \\
\citet{zoghi2014rucb,zoghi2015copeland} & Pairwise scalar duels & One matrix $P$ & Condorcet / Copeland & Scalar winner semantics & Scalar rules discard incomparable Pareto-optimal arms. \\
\citet{audiffren2017posets} & Hidden-poset comparisons & Latent poset & Maximal elements & Comparability oracle & Collapsing criteria discards which objective blocks dominance. \\
\textbf{This work} & Query $(i,j,d)$, Bernoulli duel & Probabilities $p_{ij}^{d}$ & Bracketed Pareto set & No utility, transitivity, or cone & Certificates exploit all-objective witnesses and 1-objective blockers. \\
\bottomrule
\end{tabular}
\caption{Technical comparison between MODB and the closest pure-exploration, dueling, and hidden-poset settings.}
\label{tab:related-comparison}
\end{table*}

%% file: Sections/03_problem.tex
\section{Problem Formulation}

Let $\arms=\{1,\ldots,K\}$ be a finite set of arms and $\objs=\{1,\ldots,D\}$ be a finite set of objectives.
Each objective $d\in\objs$ has an unknown reciprocal preference matrix $P^d=(p_{ij}^{d})_{i,j\in\arms}$ satisfying $p_{ij}^{d}+p_{ji}^{d}=1$ and $p_{ii}^{d}=\half$, where $p_{ij}^{d}$ is the probability that arm $i$ beats arm $j$ on objective $d$.
Throughout, $\delta\in(0,1/2)$ denotes failure probability, $\epsilon\in(0,1/2)$ denotes bracket tolerance, and the two decision thresholds are $\thetazero=\half$ and $\thetaone=\half+\epsilon$.

\paragraph{Objective-wise dueling feedback.}
At each round, the learner selects $(i,j,d)$ with $i\ne j$ and observes an independent outcome $Y_{ij}^{d}\sim\operatorname{Bernoulli}(p_{ij}^{d})$, where $Y_{ij}^{d}=1$ means $i$ beats $j$ on objective $d$.
Our primary cost measure counts unit objective-wise comparisons.
When an interface returns the full vector $(Y_{ij}^{1},\ldots,Y_{ij}^{D})$ in one pair interaction, that corresponds to $D$ unit observations in one batch, a trade-off we evaluate empirically below.
Single-bit overall comparisons between $i$ and $j$ cannot generally identify the Pareto set without assuming a utility family, randomized scalarization, or preference contexts, because distinct fronts can generate identical aggregate win probabilities.
Objective-wise duels resolve this identifiability barrier directly.

\begin{definition}[Pareto dominance and Pareto set]
Arm $i$ Pareto-dominates arm $j$, written $i\dom j$, if $p_{ij}^{d}\ge \half$ for all $d\in\objs$ and $p_{ij}^{d}>\half$ for some $d\in\objs$.
The true Pareto set is
\begin{equation}
    \pareto=\{j\in\arms:\nexists i\in\arms \text{ such that } i\dom j\}.
\end{equation}
\end{definition}

Viewing dominance as a directed graph with edge $i\to j$ when $i\dom j$, $\pareto$ consists of all vertices with zero in-degree.
When objectives come from latent transitive utilities, $\pareto$ coincides with the classical Pareto frontier.
Without transitivity, however, the dominance graph may contain cycles or be empty.
For instance, three arms with $p_{12}^d=p_{23}^d=p_{31}^d=0.7$ for every $d\in\objs$ form a cycle $1\dom 2\dom 3\dom 1$ with $\pareto=\emptyset$.
If arm $1$ is eliminated by challenger $3$ before arm $2$ is eliminated, removing arm $1$ from the challenger pool leaves arm $2$ permanently uneliminated.
To keep correctness model-free, our algorithm removes arms only from the output candidate set while keeping every arm in $\arms$ available as a challenger.

Exact identification of $\pareto$ is statistically impossible without margin separation near dominance boundaries.

\begin{proposition}[Boundary non-identifiability]
\label{prop:boundary}
Fix $\theta\in(0,1)$.
No sequential rule observing i.i.d.\ $\operatorname{Bernoulli}(p)$ samples can, for all $p\in[0,1]$, decide whether $p\ge\theta$ or $p<\theta$ with error at most $\delta<1/2$ while stopping almost surely at $p=\theta$.
\end{proposition}

Applying Proposition~\ref{prop:boundary} at $\thetazero=1/2$ and $\thetaone=1/2+\epsilon$ motivates a bracketed target that protects every true Pareto arm while permitting ambiguity within margin $\epsilon$ of strict dominance.

\begin{definition}[Safe $\epsilon$-dominance and PAC target]
For $\epsilon\in(0,\half)$, set $\thetazero=\half$ and $\thetaone=\half+\epsilon$.
Arm $i$ safely $\epsilon$-dominates arm $j$, written $i\safedom j$, if $p_{ij}^{d}\ge \thetazero$ for all $d\in\objs$ and $p_{ij}^{d}>\thetaone$ for some $d\in\objs$.
The safely $\epsilon$-undominated set is $\epspareto=\{j\in\arms:\nexists i\in\arms \text{ such that } i\safedom j\}$.
An output $\widehat{\mathcal{P}}\subseteq\arms$ is $(\epsilon,\delta)$-PAC if, with probability at least $1-\delta$,
\begin{equation}
    \label{eq:pac-target}
    \pareto\subseteq \widehat{\mathcal{P}}\subseteq \epspareto.
\end{equation}
\end{definition}

The strict inequality $p_{ij}^{d}>\thetaone$ treats equality at $\thetaone$ as a boundary case rather than elimination evidence.
As a minimal example, consider $K=4$ arms and $D=2$ objectives induced by monotone score differences over $\mu_1=(0.9,0.2)$, $\mu_2=(0.6,0.6)$, $\mu_3=(0.2,0.9)$, and $\mu_4=(0.4,0.3)$.
Arms $1,2,3$ are mutually non-dominated and arm $4$ is dominated by arm $2$.
Eliminating arm $4$ via challenger $2$ requires certifying both objectives, whereas ruling out that arm $1$ safely dominates arm $3$ requires sampling only objective $2$ until $p_{13}^{2}<1/2$ is clear.
\algname{} exploits this short-circuit asymmetry systematically.

%% file: Sections/04_method.tex
\section{\algname}

For each ordered pair $(i,j)$ and objective $d$, let $n_{ij}^{d}(t)$ count the physical queries issued in direction $(i,j,d)$ up to time $t$.
By reciprocity ($p_{ji}^{d}=1-p_{ij}^{d}$), each query of $(i,j,d)$ updates both ordered directions.
Let $N_{ij}^{d}(t)=N_{ji}^{d}(t)=n_{ij}^{d}(t)+n_{ji}^{d}(t)$ be the shared observation count and $\widehat p_{ij}^{d}(t)=1-\widehat p_{ji}^{d}(t)$ be the empirical win rate.
For $n\ge 1$, define the anytime Hoeffding confidence radius
\begin{equation}
    \rad(n,\delta)=
    \sqrt{\frac{\log(4K^2D n^2/\delta)}{2n}},
\end{equation}
and set $L_{ij}^{d}(t)=\max\{0,\widehat p_{ij}^{d}(t)-\rad(N_{ij}^{d}(t),\delta)\}$ and $U_{ij}^{d}(t)=\min\{1,\widehat p_{ij}^{d}(t)+\rad(N_{ij}^{d}(t),\delta)\}$, with $L_{ij}^{d}(t)=0$, $U_{ij}^{d}(t)=1$, and $\rad(0,\delta)=\infty$ when $N_{ij}^{d}(t)=0$.

\paragraph{Safe dominance and rejection certificates.}
At time $t$, challenger $i$ certifiably safely dominates candidate $j$ when
\begin{align}
    \operatorname{DomCert}_{ij}(t)
    \Longleftrightarrow&
    \left[\forall d\in\objs,\ L_{ij}^{d}(t)\ge \thetazero\right]
    \nonumber\\
    &\text{and }
    \left[\exists d\in\objs,\ L_{ij}^{d}(t)> \thetaone\right].
\end{align}
It is certifiably rejected as a safe dominator when
\begin{align}
    \operatorname{Reject}_{ij}(t)
    \Longleftrightarrow&
    \left[\exists d\in\objs,\ U_{ij}^{d}(t)< \thetazero\right]
    \nonumber\\
    &\text{or }
    \left[\forall d\in\objs,\ U_{ij}^{d}(t)\le \thetaone\right].
\end{align}
The first rejection branch detects a single blocking objective on which $i$ loses to $j$, while the second proves no objective can provide strict $\epsilon$-improvement.
Pair $(i,j)$ is unresolved, written $\operatorname{Unresolved}_{ij}(t)$, when neither $\operatorname{DomCert}_{ij}(t)$ nor $\operatorname{Reject}_{ij}(t)$ holds.

\paragraph{Certificate-aware scheduler.}
For an unresolved pair $(i,j)$, only objectives whose intervals still cross $\thetazero$ or $\thetaone$ can alter certificate status:
\begin{equation}
    \begin{aligned}
    \mathcal{U}_{ij}(t)=&
    \{d:L_{ij}^{d}(t)<\thetazero\le U_{ij}^{d}(t)\}\\
    &\cup
    \{d:L_{ij}^{d}(t)\le\thetaone< U_{ij}^{d}(t)\}.
    \end{aligned}
\end{equation}
For active candidate $j\in\activeset$, let $\mathcal{I}_{j}(t)=\{i\in\arms\setminus\{j\}:\operatorname{Unresolved}_{ij}(t)\}$ denote its unresolved all-arm challengers.
To prioritize likely dominance witnesses before falling back to uncertainty, \algname{} scores each unresolved pair via $Q_{ij}(t)=(a_{ij}(t), b_{ij}(t), c_{ij}(t), r_{ij}(t))$, where $a_{ij}(t)$ counts sampled objectives with $\widehat p_{ij}^{d}(t)\ge\thetazero$, $b_{ij}(t)\in\{0,1\}$ indicates whether some sampled objective satisfies $\widehat p_{ij}^{d}(t)>\thetaone$, $c_{ij}(t)$ counts sampled objectives for $(i,j)$, and $r_{ij}(t)=\max_{d\in\mathcal{U}_{ij}(t)}\rad(N_{ij}^{d}(t),\delta)$.
The scheduler selects $j\in\activeset$ with nonempty $\mathcal I_j(t)$ maximizing $|\mathcal I_j(t)|$, breaking ties by $\max_{i\in\mathcal I_j(t)}Q_{ij}(t)$, and then chooses $i\in\mathcal I_j(t)$ maximizing $Q_{ij}(t)$.

Within pair $(i,j)$, unseen objectives in $\mathcal U_{ij}(t)$ are sampled first, breaking unseen-objective ties uniformly at random.
For seen objectives in $\mathcal U_{ij}(t)$, let $r_d=\rad(N_{ij}^{d}(t),\delta)$ and write the threshold-crossing events as $C_0^d=\{L_{ij}^{d}<\thetazero\le U_{ij}^{d}\}$ and $C_1^d=\{L_{ij}^{d}\le\thetaone< U_{ij}^{d}\}$.
The seen objective is chosen by maximizing the mutually exclusive four-tier lexicographic priority
\begin{equation}
\label{eq:obj-priority}
\pi_{ij}^{d}(t)=
\begin{cases}
(4,-(U_{ij}^{d}-\thetazero),r_d),&
C_0^d,\ \widehat p_{ij}^{d}<\thetazero,\\
(3,-(\thetazero-L_{ij}^{d}),r_d),&
C_0^d,\ \widehat p_{ij}^{d}\ge\thetazero,\\
(2,-(\thetaone-L_{ij}^{d}),r_d),&
\neg C_0^d, C_1^d,\ \widehat p_{ij}^{d}>\thetaone,\\
(1,-|\widehat p_{ij}^{d}-\thetaone|,r_d),&
\neg C_0^d, C_1^d,\ \widehat p_{ij}^{d}\le\thetaone.
\end{cases}
\end{equation}
Remaining equal-priority ties for candidates, challengers, and seen objectives break deterministically by index (largest candidate index, smallest challenger index, and smallest objective index).
The four tiers in \eqref{eq:obj-priority} partition $\mathcal U_{ij}(t)$ cleanly: tiers 4 and 3 resolve $\thetazero$-crossing coordinates to trigger fast short-circuit rejection (tier 4) or confirm non-worseness (tier 3), while tiers 2 and 1 close remaining $\thetaone$-crossing coordinates.
Algorithm~\ref{alg:paretoduel} details the full procedure.

\begin{algorithm}[t]
\caption{\algname}
\label{alg:paretoduel}
\begin{algorithmic}[1]
\REQUIRE Arms $\arms$, objectives $\objs$, margin $\epsilon\in(0,\half)$, confidence $\delta$
\STATE Initialize $\activeset\leftarrow\arms$ and all counts to zero.
\LOOP
    \STATE $\mathrm{eliminated}\leftarrow\mathrm{false}$.
    \FOR{each $j\in\activeset$}
        \IF{$\exists i\in\arms\setminus\{j\}$ with $\operatorname{DomCert}_{ij}(t)$}
            \STATE $\activeset\leftarrow \activeset\setminus\{j\}$ and $\mathrm{eliminated}\leftarrow\mathrm{true}$.
        \ENDIF
    \ENDFOR
    \STATE \textbf{if} $\mathrm{eliminated}$ \textbf{then continue}
    \STATE Form $\mathcal{R}_t=\{(i,j):j\in\activeset,\, i\in\mathcal{I}_j(t)\}$.
    \STATE \textbf{if} $\mathcal{R}_t=\emptyset$ \textbf{then break}
    \STATE Select $j\in\activeset$ with $\mathcal I_j(t)\ne\emptyset$ maximizing $|\mathcal I_j(t)|$, breaking ties by $\max_{i\in\mathcal I_j(t)}Q_{ij}(t)$.
    \STATE Select $i\in\mathcal I_j(t)$ maximizing $Q_{ij}(t)$.
    \STATE Select a random unseen $d\in\mathcal{U}_{ij}(t)$ if one exists, else $d\in\mathcal{U}_{ij}(t)$ maximizing $\pi_{ij}^{d}(t)$.
    \STATE Query $(i,j,d)$ and update both reciprocal intervals.
\ENDLOOP
\RETURN $\widehat{\mathcal{P}}=\activeset$.
\end{algorithmic}
\end{algorithm}

\paragraph{Mechanism intuition.}
Treating Pareto dominance as a short-circuited conjunction focuses samples strictly on certificate-relevant coordinates.
If any objective satisfies $U_{ij}^{d}(t)<\thetazero$, we can reject challenger $i$ for $j$ at time $t$ without querying the other $D-1$ objectives. A later query in the reverse direction can update the same interval.
Likewise, if every objective satisfies $U_{ij}^{d}(t)\le\thetaone$, no $\epsilon$-margin witness exists and $(i,j)$ closes immediately.
Because Theorems~\ref{thm:pac} and~\ref{thm:upper} hold for any priority supported on $\mathcal U_{ij}(t)$, the scheduler can prioritize likely blockers and witnesses without affecting soundness.

%% file: Sections/05_theory.tex
\newpage
\section{Theoretical Guarantees}

We establish three guarantees for unit objective-wise comparisons and $\epsilon\in(0,\half)$: scheduler-independent bracket soundness, a certificate-dependent complexity decomposition separating favorable certificate cost from discovery overhead, and a matching front-size-$W$ lower bound.
Complete proofs appear in Appendices~\ref{app:upper-bound} and~\ref{app:lower-bound}.

Let $\mathcal{E}$ be the uniform confidence event that $|\widehat p_{ij,n}^{d}-p_{ij}^{d}|\le \rad(n,\delta)$ for every ordered pair $(i,j)$, objective $d\in\objs$, and sample count $n\ge 1$.
By Hoeffding's inequality and a union bound over $K^2D$ ordered pair-objectives and all $n\ge 1$ (using $\sum_{n\ge 1}n^{-2}\le 2$), we have $\Pr(\mathcal{E})\ge 1-\delta$.

\begin{theorem}[Soundness and bracket correctness]
\label{thm:pac}
Suppose $\mathcal{E}$ holds.
Every arm eliminated by Algorithm~\ref{alg:paretoduel} lies outside $\pareto$.
Moreover, whenever Algorithm~\ref{alg:paretoduel} terminates, $\pareto\subseteq \widehat{\mathcal{P}}\subseteq \epspareto$.
\end{theorem}

The proof uses only two invariants: eliminated arms remain in the challenger pool $\arms$, and sampled objectives lie in $\mathcal U_{ij}(t)$.
Thus any priority rule supported on $\mathcal U_{ij}(t)$ preserves exact soundness.

\begin{corollary}[Finite stopping under separation]
\label{cor:finite-pac}
Assume global separation $\Delta_{\min}=\min_{i\ne j,d,\theta}|p_{ij}^{d}-\theta|>0$ over $d\in\objs$ and $\theta\in\{\thetazero,\thetaone\}$.
Then Algorithm~\ref{alg:paretoduel} stops after finitely many comparisons and returns an $(\epsilon,\delta)$-PAC Pareto bracket with probability at least $1-\delta$.
\end{corollary}

\paragraph{Boundary ties and $(\eta,\epsilon)$ relaxation.}
At an exact tie $p_{ij}^{d}=\thetazero=1/2$, global separation fails ($\Delta_{\min}=0$) and Proposition~\ref{prop:boundary} precludes guaranteed stopping.
Even then, Theorem~\ref{thm:pac} preserves no-false-elimination on $\mathcal E$ at every round and bracket validity upon termination.
Lowering $\thetazero$ to $\half-\eta$ for $\eta\in(0,1/2)$ changes the target. The certificates then identify the arms undominated under the relaxed rule on $\mathcal E$ upon termination, but may eliminate an arm in the original $\pareto$ (Appendix~\ref{app:shift}).

\paragraph{Certificate-dependent upper bound.}
A threshold fact is $c=(i,j,d,\theta,s)$ with $\theta\in\{\thetazero,\thetaone\}$, sign $s\in\{+,-\}$ indicating the true side of $\theta$, and gap $\Delta_c=|p_{ij}^{d}-\theta|$.
On $\mathcal E$, every query $d\in\mathcal U_{ij}(t)$ charges an unresolved threshold fact whose interval crosses $\theta$ (charging $\thetazero$ when $C_0^d$ holds and $\thetaone$ otherwise).
Because $|\widehat p_{ij,n}^{d}-p_{ij}^{d}|\le\rad(n,\delta)$ implies $L_{ij}^{d}\ge p_{ij}^{d}-2\rad(n,\delta)$ and $U_{ij}^{d}\le p_{ij}^{d}+2\rad(n,\delta)$, once $\rad(n,\delta)\le\Delta_c/3$ the interval separates strictly from $\theta$, bounding charges to $c$ by $O(\log(KD/(\delta\Delta_c))/\Delta_c^2)$.
Let $\cert_{\mathrm{alg}}(\nu)$ be the facts charged by Algorithm~\ref{alg:paretoduel}.

\begin{theorem}[Certificate-dependent upper bound]
\label{thm:upper}
On $\mathcal{E}$, if every fact in $\cert_{\mathrm{alg}}(\nu)$ has positive gap $\Delta_c>0$, Algorithm~\ref{alg:paretoduel} stops after at most
\begin{equation}
    T
    \le
    \sum_{c\in\cert_{\mathrm{alg}}(\nu)}
    O\!\left(
    \frac{\log(KD/(\delta\Delta_c))}{\Delta_c^2}
    \right)
\end{equation}
unit objective-wise comparisons.
\end{theorem}

Replacing $\cert_{\mathrm{alg}}(\nu)$ by all ordered threshold facts gives the conservative scheduler-independent bound:

\begin{corollary}[Worst-case gap bound]
\label{cor:worst-gap}
On $\mathcal E$, if $\Delta_{\min}>0$, Algorithm~\ref{alg:paretoduel} stops after at most $\widetilde O(K(K-1)D/\Delta_{\min}^2)$ unit objective-wise comparisons.
\end{corollary}

To isolate scaling with Pareto-front size $W=|\pareto|$, fix a reference certificate set $\cert_{\mathrm{ref}}$ before the run: suppose each of the $K-W$ non-Pareto arms has a safe-dominating witness ($D$ non-worseness facts plus one strict-improvement fact) and each of the $W(K-1)$ Pareto-arm/challenger pairs has a below-$\thetazero$ blocker, giving $|\cert_{\mathrm{ref}}|\le (D+1)(K-W)+W(K-1)$.

\begin{corollary}[Favorable-certificate complexity]
\label{cor:width}
Suppose $\cert_{\mathrm{alg}}(\nu)\subseteq\cert_{\mathrm{ref}}$ and every fact in $\cert_{\mathrm{ref}}$ has gap at least $\Gamma$.
Then on $\mathcal{E}$,
\begin{equation}
    T
    =
    \widetilde O\!\left(
    \frac{D(K-W)+W(K-1)}{\Gamma^2}
    \right).
\end{equation}
\end{corollary}

An online scheduler does not know $\cert_{\mathrm{ref}}$ a priori and incurs initialization and discovery queries, including unseen-first warmup visits on Pareto pairs ($T_{\mathrm{init}}\le DK(K-1)/2$ physical first visits under reciprocal updates, independent of $\Gamma$) and exploratory facts on non-witness challengers or non-blocking coordinates.
Accounting for all extra charged facts gives Algorithm~\ref{alg:paretoduel}'s general decomposition.

\begin{corollary}[General bound with discovery overhead]
\label{cor:search-cost}
Let $B_{\mathrm{extra}}=|\cert_{\mathrm{alg}}(\nu)\setminus\cert_{\mathrm{ref}}|$ count all distinct charged facts outside $\cert_{\mathrm{ref}}$ (covering unseen-first visits, non-blocking Pareto-pair queries, and non-witness challenger queries before elimination).
On $\mathcal{E}$, if every charged fact in $\cert_{\mathrm{alg}}(\nu)$ has gap at least $\Gamma$, then
\begin{equation}
    T
    =
    \widetilde O\!\left(
    \frac{D(K-W)+W(K-1)+B_{\mathrm{extra}}}{\Gamma^2}
    \right),
\end{equation}
with $B_{\mathrm{extra}}\le 2K(K-1)D$ in the worst case.
\end{corollary}

Separating the $\Gamma$-independent first-visit pass $T_{\mathrm{init}}\le DK(K-1)/2$ from subsequent resampled non-certificate coordinates $B_{\mathrm{search}}$ gives $T\le T_{\mathrm{init}}+\widetilde O((D(K-W)+W(K-1)+B_{\mathrm{search}})/\Gamma^2)$.

\begin{corollary}[Zero-overhead certificate condition]
\label{cor:favorable-scheduler}
Suppose that for each non-Pareto arm the scheduler charges only the $D$ non-worseness facts and the single strict-improvement fact of its designated witness in $\cert_{\mathrm{ref}}$. For each Pareto-arm/challenger pair, suppose it charges only the designated blocking fact. Then $B_{\mathrm{extra}}=0$, and the gap assumption of Corollary~\ref{cor:width} suffices for its bound.
\end{corollary}

Thus Corollary~\ref{cor:width} captures MODB's structural certificate complexity, while Corollary~\ref{cor:search-cost} bounds Algorithm~\ref{alg:paretoduel} itself.
Establishing an a priori bound making $B_{\mathrm{extra}}$ negligible for the implemented priority heuristic remains open, and we measure $T_{\mathrm{init}}$ and search cost directly below.

\paragraph{Lower bound and front-size-$W$ hard family.}
Let $\mathcal{X}=\{(\{i,j\},d):1\le i<j\le K,\ d\in\objs\}$ denote the unordered pair-objective coordinates and $\Delta_{\mathcal X}$ the simplex over $\mathcal X$.
For $x=(\{i,j\},d)$ with $i<j$, write $p_x=p_{ij}^{d}$ under $\nu$ and $q_x=q_{ij}^{d}$ under an alternative $\lambda$.
By reciprocity, $\kl(1-p,1-q)=\kl(p,q)$, so the coordinate sample count at stopping time $\tau$ is $N_x(\tau)=n_{ij}^{d}(\tau)+n_{ji}^{d}(\tau)$ with $\sum_{x\in\mathcal X}N_x(\tau)=\tau$.
Let $\mathfrak{A}_{\epsilon}(\nu)=\{S\subseteq\arms:\pareto(\nu)\subseteq S\subseteq\epspareto(\nu)\}$ and $\operatorname{Alt}_{\epsilon}(\nu)=\{\lambda:\mathfrak{A}_{\epsilon}(\lambda)\cap\mathfrak{A}_{\epsilon}(\nu)=\emptyset\}$, and define the characteristic time $T_{\epsilon}^{\star}(\nu)$ via
\begin{equation}
    T_{\epsilon}^{\star}(\nu)^{-1}
    =
    \sup_{w\in\Delta_{\mathcal{X}}}
    \inf_{\lambda\in\operatorname{Alt}_{\epsilon}(\nu)}
    \sum_{x\in\mathcal{X}} w_x\,\kl(p_x,q_x).
\end{equation}

\begin{theorem}[Instance-dependent lower bound]
\label{thm:lower}
For any $(\epsilon,\delta)$-PAC algorithm with stopping time $\tau$ and any MODB instance $\nu$, $\E_{\nu}[\tau]\ge T_{\epsilon}^{\star}(\nu)\,\kl(1-\delta,\delta)$.
\end{theorem}

For any $K,W,D$ with $K-W\ge 3$, $D\ge 2$, and $0<\epsilon\le\Gamma/4$ ($\half+\epsilon+2\Gamma<1$), we construct a front-size-$W$ hard family using levels $H=\thetaone+2\Gamma$, $M=\thetazero+2\Gamma$, and $L=\thetazero-2\Gamma$.
Each of the $K-W$ dominated arms $b_m$ is uniquely dominated by its successor $v(m)$ in a directed cycle with vector $(H,M,\ldots,M)$, contributing $D(K-W)$ witness coordinates.
For every Pareto arm $a_w$ and dominated arm $b_m$, we set $p_{b_m,a_w}=(L,M,\ldots,M)$.
For each unordered Pareto pair $(a_u,a_w)$ ($u<w$), we assign one designated direction $p_{a_u,a_w}=(L,M,\ldots,M)$, preserving strict $\Theta(\Gamma)$ separation across all $D\ge 2$ objectives without forcing $p=1/2$ ties.
Flipping any witness coordinate to $\half-\Gamma$ or any designated blocker to $\half+\Gamma$ changes $\mathfrak{A}_{\epsilon}$ with uniform divergence $\kl(p,q)<64\Gamma^2$ across $D(K-W)+W(K-W)+\binom{W}{2}\ge \half[D(K-W)+W(K-1)]$ disjoint coordinates.
For $\delta\le 1/4$, change of measure yields
\begin{equation}
\label{eq:hard-lower}
    \E_{\nu}[\tau]
    =
    \Omega\!\left(
    \frac{D(K-W)+W(K-1)}{\Gamma^2}\log\frac1\delta
    \right).
\end{equation}

\begin{table*}[t]
\centering
\small
\setlength{\tabcolsep}{5pt}
\begin{tabular}{@{}lcccccc@{}}
\toprule
Method & $W=2$ & $W=4$ & $W=5$ & Cycle ($W=0$) & Br. & F1 ($W=4$) \\
\midrule
\algname & $\mathbf{23.8\pm2.4}$ & $\mathbf{23.3\pm2.3}$ & $\mathbf{22.2\pm1.6}$ & $\mathbf{26.0\pm1.9}$ & $1.00$ & $1.000$ \\
Random objective & $54.6\pm2.3$ & $55.6\pm3.0$ & $54.3\pm2.8$ & $56.6\pm2.2$ & $1.00$ & $1.000$ \\
Radius-LUCB & $55.8\pm2.0$ & $55.0\pm2.2$ & $54.8\pm2.3$ & $56.0\pm2.8$ & $1.00$ & $1.000$ \\
AllObjective-Elim & $63.4\pm3.3$ & $61.7\pm2.8$ & $59.9\pm2.6$ & $67.0\pm3.1$ & $1.00$ & $1.000$ \\
UniformPair & $64.2\pm4.3$ & $61.1\pm3.8$ & $60.2\pm3.4$ & $64.6\pm3.5$ & $1.00$ & $1.000$ \\
Indep.\ reconstruction & $71.5\pm1.2$ & $71.3\pm1.0$ & $71.4\pm1.0$ & --- & $1.00$ & $1.000$ \\
Active-only challenger & $20.9\pm2.1$ & $20.7\pm1.6$ & $20.0\pm1.6$ & $13.7\pm1.5$ & $0.00$ & $0.889$ \\
\bottomrule
\end{tabular}
\caption{Controlled non-transitive front-size family ($K=D=8$, $\Gamma=0.10$, $\epsilon=0.02$, $c=1.0$, 10 seeds) and empty-front cycle ($W=0$, $\pareto=\epspareto=\emptyset$). Entries are unit comparisons ($\times 10^3$), with bold marking the lowest bracket-valid count (Br.\ $=1.00$). On $W=4$, Hidden-poset collapse also fails ($54.6\text{k}$, Br.\ $=0.00$, F1 $=0.862$, FP $=1.30$).}
\label{tab:controlled-width-results}
\end{table*}

\begin{remark}[Certificate vs.\ objective-agnostic complexity]
The ratio of the worst-case coordinate count to the leading certificate count is $K(K-1)D/[D(K-W)+W(K-1)]$. This ratio has order $D$ when $W=\Theta(K)$ and $D(K-W)=O(W(K-1))$, and order $K$ when $W=o(K)$ and $W=O(D)$. It excludes discovery costs.
Closing the gap between Algorithm~\ref{alg:paretoduel}'s discovery cost $B_{\mathrm{extra}}$ and $T_{\epsilon}^{\star}(\nu)$ remains open.
\end{remark}

%% file: Sections/06_experiments.tex
\section{Experiments}

We evaluate \algname{} on synthetic non-transitive families, discretized MOO benchmarks, measured indicator tables, and an LLM-judge pilot, testing front-size scaling, certificate overhead, matched-radius efficiency, and boundary robustness.
Additional protocols and full diagnostic tables appear in Appendix~\ref{app:experimental-details}.

\paragraph{Protocol, oracles, and baselines.}
Unless we explicitly study a scaled radius ($c<1$), we use the same unscaled radius ($c=1.0$, $\delta=0.10$) for all methods. Theorem~\ref{thm:pac} applies to methods that preserve its certification and challenger rules.
For MOO and real indicator tables with entries $x_i^d$, we map values to reciprocal probabilities via $p_{ij}^{d}=\sigma(\beta a_d(x_i^d-x_j^d)/s_d)$ with $\sigma(z)=(1+e^{-z})^{-1}$, $a_d=+1$ (maximize) or $-1$ (minimize), column range $s_d$ (set to $1$ when $s_d\le 10^{-12}$), and $p_{ji}^{d}=1-p_{ij}^{d}$, so tied scores yield exact ties $p_{ij}^{d}=1/2$ without jitter.
We compare against seven reductions and ablations at matched radii. They are \emph{Random objective} (index/max-radius pair with random unresolved objective), \emph{Radius-LUCB} (largest-radius unresolved coordinate), \emph{AllObjective-Elim} (all $D$ objectives per pair), \emph{UniformPair} (uniform pair and objective), \emph{Independent reconstruction} (resolves all coordinates against $\half-\epsilon,\half,\half+\epsilon$), \emph{Hidden-poset collapse} (treats active pairs as one latent relation), and \emph{Active-only challenger} (\algname{} restricted to $\activeset$).
We report physical unit comparisons $T$, Bracket rate (\emph{Br.}, fraction satisfying \eqref{eq:pac-target}), F1 against $\pareto$, and false retentions ($\mathrm{FP}=|\widehat{\mathcal P}\setminus\pareto|$).

\begin{figure*}[t]
\centering
\includegraphics[width=0.985\textwidth]{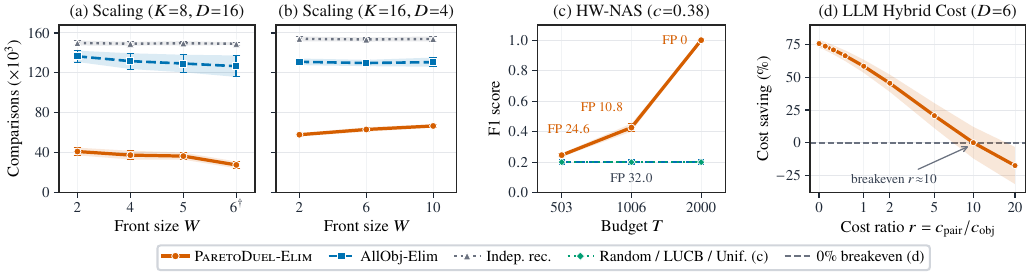}
\caption{Empirical scaling, anytime recovery, and hybrid query-cost diagnostics (mean $\pm$ 1 SD). (a,b) Front-size scaling ($D\ne K-1$, $c=1.0$, $\Gamma=0.10$, 10 seeds; all runs stop with Br.\ $=1.00$ and F1 $=1.000$; $^\dagger$chain-dominance extension at $W=6$). (c) HW-NAS fixed-budget F1 and false retentions FP ($K=36, W=4, c=0.38$, 5 seeds). (d) Total cost saving of unit-query \algname{} over batched AllObj-Elim on fixed LLM-Judge ($D=6, c=1.0$, 20 stops) across pair-to-objective cost ratios $r=c_{\mathrm{pair}}/c_{\mathrm{obj}}$.}
\label{fig:experiments}
\end{figure*}

\begin{table*}[t]
\centering
\small
\setlength{\tabcolsep}{4pt}
\begin{tabular}{@{}lcccccc@{}}
\toprule
Task ($K/D/W$, $\beta$, $\epsilon$) & \algname & Random obj. & Radius-LUCB & AllObj-Elim & UniformPair & vs.\ AllObj \\
\midrule
ZDT1 ($20/2/6$, $100$, $.02$) & $\mathbf{7.86\pm4.17}$ & $13.97\pm0.07$ & $13.97\pm0.05$ & $14.14\pm0.08$ & $14.03\pm0.19$ & $1.80\times$ \\
ZDT2 ($20/2/6$, $100$, $.02$) & $\mathbf{9.41\pm6.01}$ & $14.22\pm0.10$ & $14.27\pm0.13$ & $14.74\pm0.30$ & $14.38\pm0.28$ & $1.57\times$ \\
HW-NAS ($36/4/4$, $100$, $.05$) & $\mathbf{15.99\pm0.31}$ & $113.59\pm1.22$ & $116.11\pm0.42$ & $122.96\pm0.98$ & $119.65\pm1.19$ & $7.69\times$ \\
HelpSteer2 ($12/3/3$, $20$, $.02$) & $\mathbf{1.99\pm0.01}$ & $7.04\pm0.04$ & $7.03\pm0.02$ & $7.07\pm0.02$ & $7.09\pm0.10$ & $3.56\times$ \\
LLM-Judge ($8/6/2$, replay, $.10$) & $\mathbf{3.98\pm0.38}$ & $9.46\pm0.41$ & $10.32\pm0.34$ & $16.44\pm1.57$ & $15.78\pm1.73$ & $4.13\times$ \\
\bottomrule
\end{tabular}
\caption{Matched theoretical-radius ($c=1.0$, $\delta=0.10$) comparison across MOO (10 seeds), indicator tables (HW-NAS 5, HelpSteer2 10), and fixed LLM-judge oracle (20 seeds). Entries are unit comparisons ($\times 10^3$). All runs stop with Br.\ $=1.00$, F1 $=1.000$, and FP $=0$. On LLM-Judge, Hidden-poset uses $10.46\pm0.39\text{k}$ and Indep.\ rec.\ $77.02\pm3.47\text{k}$.}
\label{tab:matched-main-results}
\end{table*}

\paragraph{Controlled non-transitive family and front-size scaling.}
Table~\ref{tab:controlled-width-results} shows that \algname{} achieves the lowest comparison cost among all bracket-valid methods with exact recovery across every width and on the empty-front cycle.
Both assumption-adding ablations fail: Active-only loses eliminated witnesses and retains false arms (returning four arms on the empty cycle), while Hidden-poset collapse fails on $W=4$ because collapsing criteria discards blocking witnesses.

Because $M=D(K-W)+W(K-1)$ barely varies with $W$ when $D=K$, Figure~\ref{fig:experiments}(a,b) tests both $D\ne K-1$ regimes at $c=1.0$.
The curves match Corollary~\ref{cor:width}'s directional prediction: sample cost drops with $W$ when $D>K-1$ (shifting from $D$-objective witnesses to 1-objective blockers) and rises gently when $D<K-1$ (more blocker rejections), staying well below both baselines throughout.

\paragraph{Initialization and certificate-search diagnostics.}
Across $\Gamma\in\{0.14,0.10,0.06,0.04\}$ on the controlled family ($c=1.0$), first-visit warmup remains fixed ($T_{\mathrm{init}}\le DK(K-1)/2$) and becomes negligible as $\Gamma$ decreases ($2.07\%$ down to $0.10\%$ of $T$).
Every rejection closes via a single blocking objective, and \algname{} cuts charged search overhead $B_{\mathrm{search}}/M$ by roughly half on the hard family and $7.6\times$ on ZDT1/ZDT2 relative to UniformPair.
A two-arm Pareto check ($K=W=2$, $D\in\{2,8,32,128\}$) confirms unseen-first visits scale linearly with $D$, directly supporting Corollary~\ref{cor:search-cost}.

\paragraph{Finite MOO, indicator tables, and LLM-judge replay.}
We evaluate discretized ZDT1/ZDT2 \citep{zitzler2000comparison}, measured tables from HW-NAS-Bench FBNet \citep{li2021hwnasbench} and HelpSteer2 \citep{wang2024helpsteer2}, and a same-prompt LLM-judge pilot \citep{ouyang2022training,zheng2023judging} comparing eight responses on six criteria via \texttt{deepseek-v4-pro} (temperature $0.4$, $84$ joint batches $=504$ labels replayed as a fixed oracle).
Table~\ref{tab:matched-main-results} confirms consistent savings over AllObjective-Elim and every adaptive baseline across all five tasks under strict $c=1.0$, with exact bracket recovery on every run.

\paragraph{Fixed-budget recovery and scaled radii.}
Figure~\ref{fig:experiments}(c) highlights anytime recovery speed on HW-NAS at matched $c=0.38$: \algname{} reaches exact recovery within $2\text{k}$ labels while all four adaptive baselines remain stuck at the initial candidate set.
Comparable matched scaled-radius savings hold on HelpSteer2 ($c=0.24$) and LLM-Judge ($c=0.48$, where \texttt{certificate/nonworse} cuts cost nearly $4\times$ below \texttt{index/strict}).
Theorem~\ref{thm:pac} does not cover $c<1$. At $c=0.35$ on DTLZ2 \citep{deb2002scalable}, \algname{} made one certified error in ten runs.

\paragraph{Near-tie boundary behavior.}
Exact ties violate the separation assumption of Corollary~\ref{cor:finite-pac}, while small positive gaps can delay stopping. We examine MovieLens \citep{harper2015movielens} ($394$ exact $\thetazero$-ties), WFG1 \citep{huband2005toolkit}, and DTLZ2.
Because $Q_{ij}(t)$ ranks empirical non-worseness ahead of confidence radius $r_{ij}(t)$, witness-greedy \texttt{certificate/nonworse} lingers on near-tied pairs and hits the budget cap in half or more runs across these tasks at $c=1.0$, yet every stopped run incurs zero bracket error (consistent with Theorem~\ref{thm:pac}).
The radius-driven \texttt{index/strict} variant also retains the certificate rules. At $c=0.36$ on MovieLens it stops in every run and uses fewer labels than all bracket-valid baselines, while Hidden-poset attains $\text{Br.}=0.80$. This comparison changes both the scheduler and the radius.

\paragraph{Batched query costs and judge uncertainty.}
When an evaluator scores all $D$ objectives in one pair interaction at pair-to-objective cost ratio $r=c_{\mathrm{pair}}/c_{\mathrm{obj}}$, Figure~\ref{fig:experiments}(d) shows that unit-wise \algname{} stays cheaper than batched AllObjective-Elim up to $r\approx 10$ before full-vector batching overtakes once pair-reading cost dominates.
Because the pilot replays three empirical repeats rather than online API calls, perturbing the oracle via $20$ Beta posterior draws $p_{ij}^{d}\sim\operatorname{Beta}(w+1,4-w)$ shifts $\pareto$ on $19/20$ draws, yet \algname{} still records zero bracket error across all stopped runs ($\text{F1}\ge 0.90$).

\paragraph{Scope and limitations.}
Our analysis assumes finite arms, independent Bernoulli noise, and $O(K^2D)$ memory, whereas correlated errors, drifting preferences, and continuous arm spaces need structured or dependence-aware extensions (Appendix~\ref{app:scope}).
Bounding discovery overhead $B_{\mathrm{extra}}$ a priori and preventing greedy lock-in under exact $\thetazero$-ties remain open.
In human-facing deployments, objective definitions and judge biases should be disclosed and audited so certified Pareto sets are not misread as value-neutral.

%% file: Sections/07_conclusion.tex
\section{Conclusion}

We formulated multi-objective dueling bandits for fixed-confidence Pareto set identification from objective-wise pairwise preferences, without latent utilities, transitivity, or scalarization.
By turning Pareto dominance's conjunctive asymmetry into safe dominance and short-circuit rejection certificates over an all-arm challenger pool, \algname{} achieves model-free $(\epsilon,\delta)$-PAC recovery and isolates certificate complexity $\widetilde O((D(K-W)+W(K-1))/\Gamma^2)$ alongside explicit discovery overhead, matched up to logarithmic factors by a front-size-$W$ lower bound for all $D\ge 2$.
At matched unscaled radii, AllObjective-Elim uses $1.57$ to $7.69$ times as many comparisons as \algname{} on the five tasks in Table~\ref{tab:matched-main-results}. The advantage can disappear near ties or when comparisons are batched.
Open directions include instance-optimal allocation, a priori discovery bounds, tie-resilient scheduling, dependent feedback, and personalized second-stage elicitation.

\section{Acknowledgments}
This work was supported in part by the National Natural Science Foundation of China under Grant No. 52505260.

%% file: Sections/08_upper_bound.tex
\section{Proofs for the Upper Bound}
\label{app:upper-bound}

\subsection{Boundary Non-Identifiability}

\begin{proof}[Proof of Proposition~\ref{prop:boundary}]
Suppose a sequential rule stops almost surely at $p=\theta$ and let $A$ denote the event that it outputs $p\ge\theta$.
Correctness at $p=\theta$ requires $\Pr_{\theta}(A)\ge 1-\delta$.
For any $\eta>0$, pick a finite horizon $m$ such that $\Pr_{\theta}(A,\tau\le m)\ge 1-\delta-\eta$.
On histories of length at most $m$, the Bernoulli product measures under $p=\theta-\alpha$ converge in total variation to those under $p=\theta$ as $\alpha\downarrow 0$.
Hence for sufficiently small $\alpha>0$, $\Pr_{\theta-\alpha}(A)\ge 1-\delta-2\eta$.
Yet correctness at $p=\theta-\alpha<\theta$ requires $\Pr_{\theta-\alpha}(A)\le\delta$.
Choosing $\eta<(1-2\delta)/2$ contradicts $\delta<1/2$.
The identical argument applies to any coordinate threshold at $\thetazero=1/2$ or $\thetaone=1/2+\epsilon$.
\end{proof}

\subsection{Notation, Physical Counts, and Uniform Confidence}

Except in Appendix~\ref{app:shift}, $\thetazero=\half$ and $\thetaone=\half+\epsilon$.
For an ordered pair $(i,j)$ and objective $d$, $n_{ij}^{d}(t)$ counts physical queries issued in direction $(i,j,d)$, while $N_{ij}^{d}(t)=N_{ji}^{d}(t)=n_{ij}^{d}(t)+n_{ji}^{d}(t)$ counts total shared observations.
A threshold fact is $c=(i,j,d,\theta,s)$ with $\theta\in\{\thetazero,\thetaone\}$ and $s\in\{+,-\}$: for $\thetazero$, $+$ denotes $p_{ij}^{d}\ge\thetazero$ and $-$ denotes $p_{ij}^{d}<\thetazero$; for $\thetaone$, $+$ denotes $p_{ij}^{d}>\thetaone$ and $-$ denotes $p_{ij}^{d}\le\thetaone$.
In both cases $\Delta_c=|p_{ij}^{d}-\theta|$.

\begin{lemma}[Uniform confidence]
\label{lem:uniform}
Let $\mathcal{E}$ be the event that $|\widehat p_{ij,n}^{d}-p_{ij}^{d}|\le\rad(n,\delta)$ for every ordered pair $(i,j)$, objective $d\in\objs$, and sample count $n\ge 1$.
Then $\Pr(\mathcal{E})\ge 1-\delta$.
\end{lemma}

\begin{proof}
For fixed $(i,j,d,n)$, Hoeffding's inequality yields
\begin{align*}
    \Pr\!\left(|\widehat p_{ij,n}^{d}-p_{ij}^{d}|>\rad(n,\delta)\right)
    &\le 2\exp\!\left(-2n\rad(n,\delta)^2\right)\\
    &= \frac{\delta}{2K^2Dn^2}.
\end{align*}
Taking a union bound over all $K^2D$ ordered pair-objectives and all $n\ge 1$ gives total failure probability at most
\[
    \sum_{i,j,d}\sum_{n\ge 1}\frac{\delta}{2K^2Dn^2}
    = \frac{\delta}{2}\cdot\frac{\pi^2}{6}
    < \delta.
\]
Because the bound holds simultaneously for every $n\ge 1$, adaptive sampling does not invalidate $\mathcal E$.
\end{proof}

\subsection{Soundness of Certificates and PAC Correctness}

\begin{lemma}[Dominance certificate soundness]
\label{lem:dom-sound}
On $\mathcal{E}$, $\operatorname{DomCert}_{ij}(t)$ implies $i\safedom j$.
\end{lemma}

\begin{proof}
Under $\operatorname{DomCert}_{ij}(t)$, $L_{ij}^{d}(t)\ge\thetazero$ for all $d\in\objs$ and $L_{ij}^{d'}(t)>\thetaone$ for some $d'\in\objs$.
On $\mathcal E$, $p_{ij}^{d}\ge L_{ij}^{d}(t)$ for all $d$, giving $p_{ij}^{d}\ge\thetazero$ for all $d$ and $p_{ij}^{d'}>\thetaone$, i.e., $i\safedom j$.
\end{proof}

\begin{lemma}[Rejection certificate soundness]
\label{lem:reject-sound}
On $\mathcal{E}$, $\operatorname{Reject}_{ij}(t)$ implies $\neg(i\safedom j)$.
\end{lemma}

\begin{proof}
If $U_{ij}^{d}(t)<\thetazero$ for some $d$, then $p_{ij}^{d}\le U_{ij}^{d}(t)<\thetazero$ on $\mathcal E$, refuting non-worseness.
If $U_{ij}^{d}(t)\le\thetaone$ for every $d$, then $p_{ij}^{d}\le\thetaone$ for every $d$, refuting strict $\epsilon$-improvement.
\end{proof}

\begin{lemma}[Resolution completeness]
\label{lem:resolution-complete}
For any $(i,j)$ and time $t$, $\operatorname{Unresolved}_{ij}(t)$ implies $\mathcal U_{ij}(t)\ne\emptyset$.
\end{lemma}

\begin{proof}
Since $\operatorname{Reject}_{ij}(t)$ is false, $U_{ij}^{d}(t)\ge\thetazero$ for all $d$ and $U_{ij}^{d'}(t)>\thetaone$ for some $d'$.
Since $\operatorname{DomCert}_{ij}(t)$ is false, either some $d$ satisfies $L_{ij}^{d}(t)<\thetazero$ (so $d\in\mathcal U_{ij}(t)$ via $C_0^d$), or every $d$ satisfies $L_{ij}^{d}(t)\le\thetaone$ (so $d'\in\mathcal U_{ij}(t)$ via $C_1^{d'}$).
\end{proof}

\begin{lemma}[No false elimination]
\label{lem:no-false-elim}
On $\mathcal{E}$, $\pareto\subseteq\activeset_t$ for all $t$.
\end{lemma}

\begin{proof}
Arm $j$ is eliminated only when $\operatorname{DomCert}_{ij}(t)$ holds for some $i\in\arms\setminus\{j\}$.
By Lemma~\ref{lem:dom-sound}, $i\safedom j$, which implies $i\dom j$ because $\epsilon>0$.
Hence $j\notin\pareto$.
\end{proof}

\begin{proof}[Proof of Theorem~\ref{thm:pac}]
Lemma~\ref{lem:no-false-elim} gives $\pareto\subseteq\widehat{\mathcal P}$.
Suppose for contradiction that Algorithm~\ref{alg:paretoduel} stops with some $j\in\widehat{\mathcal P}$ and $i\in\arms\setminus\{j\}$ satisfying $i\safedom j$.
On $\mathcal E$, Lemma~\ref{lem:reject-sound} precludes $\operatorname{Reject}_{ij}(t)$.
Because $i$ remains in the all-arm challenger pool $\arms$ and $\mathcal R_t=\emptyset$ at termination, $(i,j)$ must satisfy $\operatorname{DomCert}_{ij}(t)$, which would have eliminated $j$ prior to checking $\mathcal R_t=\emptyset$, a contradiction.
Thus $\widehat{\mathcal P}\subseteq\epspareto$.
\end{proof}

\begin{proof}[Proof of Corollary~\ref{cor:finite-pac}]
Under $\Delta_{\min}>0$, every threshold fact has gap at least $\Delta_{\min}$.
By Lemma~\ref{lem:single-fact} below, each of the $2K(K-1)D$ ordered threshold facts can be charged only finitely many times on $\mathcal E$ before its interval stops crossing $\thetazero$ and $\thetaone$.
Lemma~\ref{lem:resolution-complete} then guarantees finite termination, and Theorem~\ref{thm:pac} with Lemma~\ref{lem:uniform} delivers the $(\epsilon,\delta)$-PAC guarantee.

\end{proof}

\subsection{Effect of Relaxing Non-Worseness}
\label{app:shift}
Suppose we replace $\thetazero$ throughout the algorithm by $\half-\eta$ for $0<\eta<\half$, keeping $\thetaone=\half+\epsilon$.
Write $i\succ_{\eta,\epsilon} j$ if every $p_{ij}^{d}\ge\half-\eta$ and at least one $p_{ij}^{d}>\half+\epsilon$. Let $\mathcal P_{\eta,\epsilon}$ consist of arms with no such challenger.
On $\mathcal E$, a dominance certificate implies $i\succ_{\eta,\epsilon}j$, and a rejection certificate rules it out. Therefore no member of $\mathcal P_{\eta,\epsilon}$ is eliminated. At termination, each surviving arm has rejected every challenger, so $\widehat{\mathcal P}=\mathcal P_{\eta,\epsilon}$. The same finite stopping argument applies under separation from both revised thresholds.

To see why the original inclusion can fail, consider two arms with
\[
 (p_{12}^{1},p_{12}^{2})=
 \left(\half-\frac{\eta}{2},\,\half+\epsilon+\xi\right),
 \qquad 0<\xi<\half-\epsilon .
\]
Each arm wins on one objective, so $\pareto=\{1,2\}$. Yet $1\succ_{\eta,\epsilon}2$ and $\mathcal P_{\eta,\epsilon}=\{1\}$. Thus relaxing non-worseness changes which arms are protected. The main results use $\thetazero=\half$.

\subsection{Single-Fact Complexity and Charging Bounds}

\begin{lemma}[Resolving a single threshold fact]
\label{lem:single-fact}
Fix a threshold fact $c=(i,j,d,\theta,s)$ with $\Delta_c=|p_{ij}^{d}-\theta|>0$.
On $\mathcal{E}$, once $N_{ij}^{d}(t)=n$ satisfies $\rad(n,\delta)\le\Delta_c/3$, the interval $[L_{ij}^{d}(t),U_{ij}^{d}(t)]$ no longer crosses $\theta$.
In particular, this occurs after at most
\[
    n = O\!\left(\frac{\log(KD/(\delta\Delta_c))}{\Delta_c^2}\right)
\]
shared observations of coordinate $(\{i,j\},d)$.
\end{lemma}

\begin{proof}
On $\mathcal E$, $|\widehat p_{ij,n}^{d}-p_{ij}^{d}|\le\rad(n,\delta)$, which implies
\[
    L_{ij}^{d}(t)\ge p_{ij}^{d}-2\rad(n,\delta),
    \qquad
    U_{ij}^{d}(t)\le p_{ij}^{d}+2\rad(n,\delta),
\]
where clipping to $[0,1]$ can only tighten these bounds (since $p_{ij}^{d}\in[0,1]$, $\max\{0,\widehat p-\rad\}\ge p-2\rad$ and $\min\{1,\widehat p+\rad\}\le p+2\rad$).
If $p_{ij}^{d}=\theta+\Delta_c$ and $\rad(n,\delta)\le\Delta_c/3$, then
\[
    L_{ij}^{d}(t)\ge \theta+\Delta_c-\frac{2}{3}\Delta_c = \theta+\frac{\Delta_c}{3}>\theta.
\]
Symmetrically, if $p_{ij}^{d}=\theta-\Delta_c$ and $\rad(n,\delta)\le\Delta_c/3$, then
\[
    U_{ij}^{d}(t)\le \theta-\Delta_c+\frac{2}{3}\Delta_c = \theta-\frac{\Delta_c}{3}<\theta.
\]
In either case the interval separates strictly from $\theta$, so the crossing event fails even at weak-inequality endpoints.
Solving $\sqrt{\log(4K^2Dn^2/\delta)/(2n)}\le\Delta_c/3$ yields $n=O(\log(KD/(\delta\Delta_c))/\Delta_c^2)$.
\end{proof}

\begin{proof}[Proof of Theorem~\ref{thm:upper}]
At every query step, Algorithm~\ref{alg:paretoduel} samples an objective $d\in\mathcal U_{ij}(t)$, which is nonempty by Lemma~\ref{lem:resolution-complete}.
Assign the query deterministically to the crossing fact $(i,j,d,\thetazero,s)$ if $C_0^d(t)$ holds, and to $(i,j,d,\thetaone,s)$ otherwise.
By Lemma~\ref{lem:single-fact}, each distinct fact $c\in\cert_{\mathrm{alg}}(\nu)$ with $\Delta_c>0$ can be charged at most $O(\log(KD/(\delta\Delta_c))/\Delta_c^2)$ times before its interval strictly separates from $\theta$ and can no longer receive charges.
Summing over $c\in\cert_{\mathrm{alg}}(\nu)$ yields Theorem~\ref{thm:upper}.
\end{proof}

\begin{proof}[Proof of Corollaries~\ref{cor:worst-gap}--\ref{cor:favorable-scheduler}]
Corollary~\ref{cor:worst-gap} bounds $|\cert_{\mathrm{alg}}(\nu)|\le 2K(K-1)D$ with $\Delta_c\ge\Delta_{\min}$.
For Corollary~\ref{cor:width}, each of the $K-W$ non-Pareto arms has one safe-dominating witness contributing $D$ non-worseness facts and one strict-improvement fact, while each of the $W(K-1)$ Pareto-arm/challenger pairs has one below-$\thetazero$ blocking fact, giving $|\cert_{\mathrm{ref}}|\le (D+1)(K-W)+W(K-1)=O(D(K-W)+W(K-1))$.
When $\cert_{\mathrm{alg}}(\nu)\subseteq\cert_{\mathrm{ref}}$ and all gaps are at least $\Gamma$, Theorem~\ref{thm:upper} gives $\widetilde O((D(K-W)+W(K-1))/\Gamma^2)$.

For Corollary~\ref{cor:search-cost}, $|\cert_{\mathrm{alg}}(\nu)|\le |\cert_{\mathrm{ref}}|+|\cert_{\mathrm{alg}}(\nu)\setminus\cert_{\mathrm{ref}}|=|\cert_{\mathrm{ref}}|+B_{\mathrm{extra}}$, and applying Theorem~\ref{thm:upper} when every charged fact has gap at least $\Gamma$ yields the stated bound with $B_{\mathrm{extra}}\le 2K(K-1)D$.
Note that unseen-first sampling visits each unordered pair-objective at most once before resampling, so total physical first visits satisfy $T_{\mathrm{init}}\le DK(K-1)/2$ independently of $\Gamma$.
In particular, on a two-arm Pareto instance ($K=W=2$, $\epsilon=0.1$, $p_{12}=(0.75,0.25,\ldots,0.25)$), unseen-first visits all $D$ objectives before closing either blocker, showing why $B_{\mathrm{extra}}$ must include initialization and Pareto-pair exploratory facts rather than only non-Pareto challenger searches.
Finally, under the condition of Corollary~\ref{cor:favorable-scheduler}, every charged fact lies inside $\cert_{\mathrm{ref}}$, so $B_{\mathrm{extra}}=0$ and Corollary~\ref{cor:width} follows.
\end{proof}

%% file: Sections/09_lower_bounds.tex
\section{Information-Theoretic Lower Bounds}
\label{app:lower-bound}

\subsection{Change of Measure and Characteristic Time}

Recall $\mathcal X=\{(\{i,j\},d):1\le i<j\le K,\ d\in\objs\}$, $p_x=p_{ij}^d$ under $\nu$, and $q_x=q_{ij}^d$ under $\lambda$.
By reciprocity, querying $(i,j,d)$ or $(j,i,d)$ yields the same KL divergence because $\kl(1-p,1-q)=\kl(p,q)$.
Using directed physical counts $n_{ij}^d(\tau)$, the merged coordinate count is $N_x(\tau)=n_{ij}^d(\tau)+n_{ji}^d(\tau)$ with $\sum_{x\in\mathcal X}N_x(\tau)=\tau$.

\begin{lemma}[Transportation inequality]
\label{lem:transport}
For any stopping time $\tau$, any $\mathcal F_\tau$-measurable event $E$, and any two MODB instances $\nu,\lambda$,
\[
    \sum_{x\in\mathcal{X}}\E_{\nu}[N_x(\tau)]\,\kl(p_x,q_x)
    \ge \kl\!\left(\Pr_{\nu}(E),\Pr_{\lambda}(E)\right).
\]
\end{lemma}

\begin{proof}
By the fundamental identity of sequential testing \citep{garivier2016optimal}, the expected log-likelihood ratio between $\nu$ and $\lambda$ up to $\tau$ equals $\sum_{x\in\mathcal X}\E_\nu[N_x(\tau)]\kl(p_x,q_x)$, merging both reciprocal directions into $N_x(\tau)$.
Applying the data-processing inequality to $\mathbf 1_E$ yields the inequality.
\end{proof}

\begin{proof}[Proof of Theorem~\ref{thm:lower}]
Fix $\lambda\in\operatorname{Alt}_\epsilon(\nu)$ and let $E_\nu=\{\widehat{\mathcal P}\in\mathfrak A_\epsilon(\nu)\}$.
Any $(\epsilon,\delta)$-PAC algorithm satisfies $\Pr_\nu(E_\nu)\ge 1-\delta$ and $\Pr_\lambda(E_\nu)\le\delta$ since $\mathfrak A_\epsilon(\lambda)\cap\mathfrak A_\epsilon(\nu)=\emptyset$.
Lemma~\ref{lem:transport} gives $\sum_x \E_\nu[N_x(\tau)]\kl(p_x,q_x)\ge\kl(1-\delta,\delta)$.
Setting $t=\E_\nu[\tau]$ and $w_x=\E_\nu[N_x(\tau)]/t\in\Delta_{\mathcal X}$, taking the infimum over $\lambda\in\operatorname{Alt}_\epsilon(\nu)$ and then the supremum over $w\in\Delta_{\mathcal X}$ yields $t\ge T_\epsilon^\star(\nu)\kl(1-\delta,\delta)$.
\end{proof}

\begin{corollary}[One-coordinate perturbation]
\label{cor:one-coordinate}
If $\lambda\in\operatorname{Alt}_\epsilon(\nu)$ differs from $\nu$ only on coordinate $x$, then every $(\epsilon,\delta)$-PAC algorithm satisfies
\[
    \E_{\nu}[N_x(\tau)]
    \ge \frac{\kl(1-\delta,\delta)}{\kl(p_x,q_x)}.
\]
\end{corollary}

\subsection{\texorpdfstring{Front-Size-$W$ Hard Family for All $D\ge 2$}{Front-Size-W Hard Family for All D >= 2}}

\begin{proposition}[Front-size-$W$ hard family]
\label{prop:hard-family}
For any $K,W,D$ with $K-W\ge 3$ and $D\ge 2$, and any $0<\epsilon\le\Gamma/4$ with $\half+\epsilon+2\Gamma<1$, there exists a reciprocal MODB instance $\nu$ with $|\pareto(\nu)|=|\epspareto(\nu)|=W$ and threshold separation $\Theta(\Gamma)$ such that every $(\epsilon,\delta)$-PAC algorithm with $\delta\in(0,1/2)$ satisfies
\[
    \E_{\nu}[\tau]
    \ge \frac{D(K-W)+W(K-1)}{128\Gamma^2}\,\kl(1-\delta,\delta).
\]
In particular, for $\delta\le 1/4$, $\E_{\nu}[\tau]=\Omega\!\left(\frac{D(K-W)+W(K-1)}{\Gamma^2}\log\frac1\delta\right)$.
\end{proposition}

\begin{proof}
Partition $\arms$ into Pareto arms $A=\{a_1,\ldots,a_W\}$ and dominated arms $B=\{b_1,\ldots,b_{K-W}\}$.
Define
\[
    H=\half+\epsilon+2\Gamma,\qquad
    M=\half+2\Gamma,\qquad
    L=\half-2\Gamma.
\]
Assign reciprocal preference vectors as follows (every directed assignment fixes its reverse by $1-p$):
\begin{enumerate}
    \item \emph{Cycle witnesses ($B\to B$):} Let $v(m)$ be the successor of $b_m$ in a directed cycle on $B$ (valid without opposing edges since $|B|=K-W\ge 3$). Set $p_{v(m),b_m}=(H,M,\ldots,M)$.
    \item \emph{Non-Pareto challengers of Pareto arms ($B\to A$):} For each $b_m\in B$ and $a_w\in A$, set $p_{b_m,a_w}=(L,M,\ldots,M)$.
    \item \emph{Pareto pairs ($A\to A$, designated direction):} For each unordered pair $\{a_u,a_w\}$ with $u<w$, set $p_{a_u,a_w}=(L,M,\ldots,M)$. Only this designated direction receives a one-coordinate alternative below.
    \item \emph{Remaining $B/B$ pairs:} Choose a fixed orientation and set $(L,M,\ldots,M)$.
\end{enumerate}

\emph{Exact Pareto sets.}
For every non-cycle pair assigned $(L,M,\ldots,M)$, the forward direction is blocked on coordinate $1$ ($L<\half$) while the reverse direction has vector $(1-L,1-M,\ldots,1-M)$ and is blocked on coordinate $2$ ($1-M<\half$, valid for all $D\ge 2$).
Thus every $b_m\in B$ has exactly one ordinary and safe dominator, namely $v(m)$, and no arm dominates any $a_w\in A$.
Hence $\pareto(\nu)=\epspareto(\nu)=A$, so $\mathfrak A_\epsilon(\nu)=\{A\}$.
Importantly, designating one direction per unordered $A/A$ pair avoids trying to install symmetric single-coordinate blockers in both directions simultaneously, which would force coordinates $3,\ldots,D$ to equal $1/2$ when $D>2$.

\emph{Single-coordinate alternatives.}
Consider two disjoint sets of unordered coordinates:
\begin{itemize}
    \item \emph{Witness coordinates:} For each cycle edge $(v(m),b_m)$ and each $d\in\objs$, perturb $p_{v(m),b_m}^{d}$ from $H$ or $M$ to $q_-=\half-\Gamma$ (and update its reciprocal). This breaks $b_m$'s unique dominance edge, making $b_m\in\pareto(\lambda)$. Every output in $\mathfrak A_\epsilon(\lambda)$ must contain $b_m\notin A$, so $\lambda\in\operatorname{Alt}_\epsilon(\nu)$. This yields $D(K-W)$ coordinates.
    \item \emph{Blocker coordinates:} For each $B/A$ pair $(b_m,a_w)$ and each designated $A/A$ pair $(a_u,a_w)$ ($u<w$), perturb coordinate $1$ from $L$ to $q_+=\half+\Gamma$. Because $\epsilon\le\Gamma/4$, coordinates $2,\ldots,D$ remain at $M=\half+2\Gamma>\thetaone$, while coordinate $1$ now satisfies $q_+>\thetazero$, so $a_w$ becomes safely $\epsilon$-dominated ($a_w\notin\epspareto(\lambda)$). Every output in $\mathfrak A_\epsilon(\lambda)$ excludes $a_w\in A$, so $\lambda\in\operatorname{Alt}_\epsilon(\nu)$. This yields $W(K-W)+\binom{W}{2}$ coordinates.
\end{itemize}
All $N=D(K-W)+W(K-W)+\binom{W}{2}$ perturbed coordinates belong to distinct unordered pair-objectives, and
\begin{align*}
    N &= D(K-W)+W(K-W)+\frac{W(W-1)}{2}\\
    &\ge \frac{1}{2}\left[D(K-W)+W(K-1)\right].
\end{align*}

\emph{Uniform KL bound.}
Since $H=\half+\epsilon+2\Gamma<1$ and $\epsilon>0$, we have $\Gamma<1/4$, so both $q_-=\half-\Gamma$ and $q_+=\half+\Gamma$ lie in $(1/4,3/4)$, giving $q(1-q)>3/16$.
Moreover, $|H-q_-|=\epsilon+3\Gamma\le \frac{13}{4}\Gamma$, $|M-q_-|=3\Gamma$, and $|L-q_+|=3\Gamma$, so $|p-q|\le\frac{13}{4}\Gamma$ in every alternative.
Using $\kl(p,q)\le (p-q)^2/[q(1-q)]$ gives
\[
    \kl(p,q)\le \frac{(13\Gamma/4)^2}{3/16} = \frac{169}{3}\Gamma^2 < 64\Gamma^2.
\]
Applying Corollary~\ref{cor:one-coordinate} to each of the $N$ disjoint coordinates and summing gives
\begin{align*}
    \E_{\nu}[\tau]
    &\ge \sum_{x} \E_{\nu}[N_x(\tau)]
    \ge \frac{N}{64\Gamma^2}\,\kl(1-\delta,\delta)\\
    &\ge \frac{D(K-W)+W(K-1)}{128\Gamma^2}\,\kl(1-\delta,\delta).
\end{align*}
For $\delta\le 1/4$, $\kl(1-\delta,\delta)=\Omega(\log(1/\delta))$, completing the proof.
\end{proof}

We verified this construction programmatically across $66$ base instances ($K\in\{5,8,11\}$, $W\in\{0,1,2,K-3\}$, $D\in\{2,3,8\}$, $\Gamma\in\{0.10,0.22\}$, $\epsilon=0.02$) and all $2{,}616$ single-coordinate alternatives, confirming reciprocity, exact $\pareto=\epspareto=A$, coordinate count $N$, strict threshold gaps, and $\kl(p,q)/\Gamma^2<64$.
The controlled non-transitive experimental family in Table~\ref{tab:controlled-width-results} uses a separate synthetic generator with multiple blockers on some challenger directions and is therefore referred to as a controlled front-size family rather than a verbatim instantiation of Proposition~\ref{prop:hard-family}.

%% file: Sections/10_protocols.tex
\section{Complete Experimental Protocols and Diagnostics}
\label{app:experimental-details}

\begin{table*}[t]
\captionsetup{font=small,skip=4pt}
\centering
\footnotesize
\setlength{\tabcolsep}{4pt}
\begin{tabular}{@{}lccccccc@{}}
\toprule
Task ($c$, cap) & Method & Labels ($\times 10^3$) & Stop & Br. & Cert.\ err. & Output & F1 \\
\midrule
DTLZ2 ($1.0$, $500\text{k}$) & \algname & $367.2\pm184.1$ & $0.50$ & $0.50$ & $0$ & $9.7$ & $0.768$ \\
DTLZ2 ($1.0$, $500\text{k}$) & AllObj-Elim & $55.0\pm16.0$ & $1.00$ & $1.00$ & $0$ & $6.0$ & $1.000$ \\
DTLZ2 ($0.35$, $500\text{k}$) & \algname & $69.3\pm153.2$ & $0.90$ & $0.80$ & $1$ & $6.6$ & $0.963$ \\
DTLZ2 ($0.35$, $500\text{k}$) & AllObj-Elim & $5.24\pm1.09$ & $1.00$ & $1.00$ & $0$ & $6.0$ & $1.000$ \\
\midrule
WFG1 ($1.0$, $500\text{k}$) & \algname & $454.0\pm145.6$ & $0.10$ & $0.30$ & $0$ & $14.9$ & $0.576$ \\
WFG1 ($1.0$, $500\text{k}$) & AllObj-Elim & $99.2\pm33.0$ & $1.00$ & $1.00$ & $0$ & $6.0$ & $1.000$ \\
\midrule
MovieLens ($1.0$, $150\text{k}$) & \algname{} (\texttt{cert/nw}) & $150.0\pm0.0$ & $0.00$ & $0.00$ & $0$ & $10.0$ & $0.889$ \\
MovieLens ($1.0$, $150\text{k}$) & AllObj-Elim & $114.5\pm4.8$ & $1.00$ & $1.00$ & $0$ & $8.0$ & $1.000$ \\
MovieLens ($0.36$, $150\text{k}$) & \algname{} (\texttt{idx/str}) & $\mathbf{9.06\pm0.61}$ & $1.00$ & $1.00$ & $0$ & $8.0$ & $1.000$ \\
MovieLens ($0.36$, $150\text{k}$) & AllObj-Elim & $10.76\pm0.57$ & $1.00$ & $1.00$ & $0$ & $8.0$ & $1.000$ \\
MovieLens ($0.36$, $150\text{k}$) & Hidden-poset & $9.98\pm0.51$ & $1.00$ & $0.80$ & $1$ & $8.2$ & $0.988$ \\
\bottomrule
\end{tabular}
\caption{Near-tie and exact-tie boundary diagnostics. Means include the budget consumed by capped runs. Certified errors count bracket failures only among stopped runs. At $c=0.36$, \texttt{index/strict} stops with valid brackets in all MovieLens runs.}
\label{tab:app-neartie}

\medskip
\centering
\footnotesize
\setlength{\tabcolsep}{4pt}
\begin{tabular}{@{}lccccccc@{}}
\toprule
Setting ($c=1.0$) & Method & $T$ ($\times 10^3$) & $T_{\mathrm{init}}$ & $T_{\mathrm{init}}/T$ & 1-blk. & $B_{\mathrm{search}}/M$ (chg.) & (closed) \\
\midrule
Hard $\Gamma=0.14$ & \algname & $10.46\pm0.44$ & $216.0$ & $2.07\%$ & $100\%$ & $2.41$ & $0.76$ \\
Hard $\Gamma=0.10$ & \algname & $23.34\pm2.30$ & $216.0$ & $0.93\%$ & $100\%$ & $2.40$ & $0.89$ \\
Hard $\Gamma=0.06$ & \algname & $78.20\pm8.76$ & $216.0$ & $0.28\%$ & $100\%$ & $2.52$ & $1.12$ \\
Hard $\Gamma=0.04$ & \algname & $215.63\pm15.17$ & $216.0$ & $0.10\%$ & $100\%$ & $2.52$ & $1.24$ \\
Hard $\Gamma=0.10$ & UniformPair & $61.15\pm3.77$ & $224.0$ & $0.37\%$ & $100\%$ & $4.20$ & $2.55$ \\
\midrule
ZDT1 & \algname & $7.86\pm4.17$ & $250.8$ & $3.52\%$ & $100\%$ & $0.43$ & $0.28$ \\
ZDT1 & UniformPair & $14.03\pm0.19$ & $380.0$ & $2.71\%$ & $92.8\%$ & $3.32$ & $2.09$ \\
ZDT2 & \algname & $9.41\pm6.01$ & $248.6$ & $3.15\%$ & $100\%$ & $0.39$ & $0.25$ \\
ZDT2 & UniformPair & $14.38\pm0.28$ & $380.0$ & $2.64\%$ & $91.5\%$ & $2.94$ & $1.76$ \\
\bottomrule
\end{tabular}
\caption{Certificate decomposition at $c=1.0$ (10 seeds). $T_{\mathrm{init}}$ counts distinct unordered first visits ($\le DK(K-1)/2$); 1-blk.\ denotes the share of single-blocker rejections. The last two columns report charged and closed non-witness facts divided by $M=D(K-W)+W(K-1)$.}
\label{tab:app-cert-diag}

\medskip
\begin{minipage}[t]{\columnwidth}
\centering
\footnotesize
\setlength{\tabcolsep}{3.5pt}
\begin{tabular}{@{}lcccc@{}}
\toprule
Budget $T$ & Method & F1 & Jaccard & FP \\
\midrule
$503$ & \algname & $\mathbf{0.246\pm0.011}$ & $0.140$ & $24.6$ \\
$503$ & All 4 baselines & $0.200\pm0.000$ & $0.111$ & $32.0$ \\
$1006$ & \algname & $\mathbf{0.427\pm0.026}$ & $0.272$ & $10.8$ \\
$1006$ & All 4 baselines & $0.200\pm0.000$ & $0.111$ & $32.0$ \\
$2000$ & \algname & $\mathbf{1.000\pm0.000}$ & $1.000$ & $0.0$ \\
$2000$ & All 4 baselines & $0.200\pm0.000$ & $0.111$ & $32.0$ \\
\bottomrule
\end{tabular}
\caption{Fixed-budget anytime recovery on HW-NAS ($K=36, W=4, c=0.38$, 5 seeds). The four baselines are Random objective, AllObjective-Elim, UniformPair, and Radius-LUCB.}
\label{tab:app-hwnas-budget}
\end{minipage}\hfill
\begin{minipage}[t]{\columnwidth}
\centering
\footnotesize
\setlength{\tabcolsep}{2.5pt}
\begin{tabular}{@{}lccc@{}}
\toprule
Cost ratio $r=c_{\mathrm{pair}}/c_{\mathrm{obj}}$ & $0$ & $0.5$ & $1.0$ \\
Fixed LLM saving & $+75.8\%$ & $+66.5\%$ & $+58.5\%$ \\
\midrule
Cost ratio $r=c_{\mathrm{pair}}/c_{\mathrm{obj}}$ & $2.0$ & $5.0$ & $10 / 20$ \\
Fixed LLM saving & $+45.5\%$ & $+20.8\%$ & $+0.1\% / -17.3\%$ \\
\bottomrule
\end{tabular}
\caption{Hybrid query cost savings of unit-query \algname{} over batched AllObjective-Elim on the fixed LLM oracle ($D=6, c=1.0$, 20 paired correct stops).}
\label{tab:app-mixed-cost}
\end{minipage}
\end{table*}

\paragraph{Scheduler and tie-breaking.}
The four-tier rule \eqref{eq:obj-priority} agrees with the implementation on all $21{,}656$ sampled states enumerated over $n=1,\ldots,150$, integer win counts, $\epsilon\in\{0.02,0.10\}$, and $c\in\{0.35,1.0\}$.
Ties among unseen objectives are uniform. Other ties favor the largest candidate index, then the smallest challenger and seen-objective indices.

\paragraph{Datasets and settings.}
MOO uses $K=20$, $W=6$, $\beta=100$, $\epsilon=0.02$, $\delta=0.10$, ten seeds and cap $500{,}000$, with $D=2$ for ZDT1/ZDT2 and $D=6$ for DTLZ2/WFG1.
HW-NAS-Bench uses FBNet blocks with skip-only blocks removed ($K=36, D=4, W=4$, four minimized latency/energy objectives, $\beta=100, \epsilon=0.05$, five seeds, cap $150{,}000$).
HelpSteer2 uses deduplicated prompt-response rows ($K=12, D=3, W=3$, maximized helpfulness/correctness/coherence, $\beta=20, \epsilon=0.02$, ten seeds, cap $120{,}000$).
MovieLens uses movies with $\ge 20$ ratings ($K=36, D=4, W=8$, maximized mean rating, rating count, release year, genre count, $\beta=60, \epsilon=0.02$, five seeds, cap $150{,}000$).
For the LLM pilot, \texttt{deepseek-v4-pro} (temperature $0.4$) judges $K=8$ responses to a nontechnical RL management prompt on $D=6$ objectives in $28\times3=84$ batches ($504$ labels, $W=2$, $\epsilon=\delta=0.10$, $20$ replay seeds).

\paragraph{Additional diagnostics.}
Tables~\ref{tab:app-neartie}--\ref{tab:app-mixed-cost} report near ties, certificate costs, fixed-budget recovery, and hybrid query costs, respectively.
For $K=D=8$, $W=4$, the controlled sweep uses $23.34\pm2.30\text{k}$ comparisons ($c=1.0$, 10 seeds). At $c=0.75$ the ablation uses $12.63\pm0.52\text{k}$ (5 seeds) or $13.01\pm0.62\text{k}$ (10 seeds), close to the $c^2\approx0.56$ scaling.

%% file: Sections/11_scope.tex
\section{Scope, Ethics, and Extensions}
\label{app:scope}

\paragraph{Scope.}
A single overall preference bit generally cannot identify the Pareto set without a utility or randomization model.
MODB queries individual objectives, assumes independent Bernoulli observations and stores $O(K^2D)$ entries.
Large or continuous arm spaces, correlated errors and drifting preferences call for additional structure or dependence-aware confidence sequences.

\newpage
\paragraph{Ethical considerations.}
Certificate-based sampling can reduce annotation costs in model selection, recommendation, and hardware design.
A certified front still reflects the choice of criteria and possible evaluator biases.
High-stakes applications should disclose those criteria, obtain informed consent, protect annotator privacy, and audit for bias.

\paragraph{Extensions.}
After identification, scalar dueling bandits could select a personalized option from $\widehat{\mathcal P}$. Weighted or empirical Bernstein bounds could incorporate preference strength or confidence. A lexicographic variant could filter candidates across ordered tiers of objectives.